\documentclass[11pt,a4paper,twocolumn]{article}
\usepackage[textwidth=160mm,top=22.5mm,bottom=26mm,columnsep=6mm,noheadfoot]{geometry}
\usepackage{fontspec}
\defaultfontfeatures{Ligatures=TeX}
\usepackage[english]{babel}
\usepackage{amsmath,booktabs,tabularx,color}
\definecolor{navy}{rgb}{0.04,0.11,0.55}
\usepackage[unicode,colorlinks,linkcolor=navy,urlcolor=navy,citecolor=navy,
  breaklinks,bookmarksnumbered=true]{hyperref}
\newcommand{\bodytype}{\fontsize{10.95}{13.95}\selectfont\rightskip=0pt plus 0.41em\relax}
\newcolumntype{L}[1]{>{\raggedright\arraybackslash}p{#1}}
\newcolumntype{C}[1]{>{\centering\arraybackslash}p{#1}}
\newcolumntype{R}[1]{>{\raggedleft\arraybackslash}p{#1}}
\newcolumntype{Y}{>{\raggedright\arraybackslash}X}

\makeatletter
\renewcommand\section{\@startsection{section}{1}{0pt}{-12pt plus -2pt minus -2pt}{6pt plus 1pt minus 1pt}{\normalfont\large\bfseries\raggedright}}
\renewcommand\subsection{\@startsection{subsection}{2}{0pt}{-10pt plus -2pt minus -2pt}{4.5pt plus 1pt minus 1pt}{\normalfont\normalsize\bfseries\raggedright}}
\renewcommand\@seccntformat[1]{\csname the#1\endcsname\hspace{0.72em}}
\makeatother
\newcommand{\authorblock}[3]{%
  \begin{minipage}[t]{.330\linewidth}\centering
  {\large\bfseries #1\par}
  \vspace{2pt}{\fontsize{9.6}{11.7}\selectfont\href{mailto:#2}{#2}\par}
  {\fontsize{8.85}{11}\selectfont\href{https://orcid.org/#3}{ORCID\, #3}\par}
  \end{minipage}}
\newcommand{\tbltitle}[1]{%
  \refstepcounter{table}\label{tab:\thetable}
  {\centering\small\textbf{\tablename~\thetable.}\enspace #1\par}
  \vspace{5pt}}
\newcommand{\tblnote}[1]{\par\vspace{3pt}{\fontsize{9}{10.8}\selectfont\noindent #1\par}}
\newcommand{\refentry}[3]{%
  \par\noindent\hangindent=2.15em\hangafter=1
  \makebox[2.15em][l]{\hypertarget{cite.#1}{[#1]}}#2\enspace #3\par}

\hypersetup{pdftitle={Post-Training a Russian-Language Model for Corporate Documents},pdfauthor={R. D. Karandashov, P. V. Korotkiy, V. F. Semichev},pdfsubject={Experiments, Skill Transfer, and a Comparison with T-Pro 2.0},pdflang={en-US}}
\begin{document}
\selectlanguage{english}
\twocolumn[{%
\centering
\vspace*{5pt}
{\centering\fontsize{15.6}{17.1}\selectfont\bfseries Post-Training a Russian-Language Model\\[.6pt]for Corporate Documents\par}
\vspace{4pt}
{\centering\fontsize{11.7}{13.5}\selectfont\itshape Experiments, Skill Transfer, and a Comparison with T-Pro 2.0\par}
\vspace{17pt}
\noindent\hbox to \linewidth{\hfil\authorblock{R. D. Karandashov}{roman.kd@inkomfintech.ru}{0009-0003-8592-0091}%
\authorblock{P. V. Korotkiy}{pkorotk@globus-ltd.com}{0009-0001-2153-0831}%
\authorblock{V. F. Semichev}{vf.semichev@globus-ltd.com}{0009-0007-9484-0754}\hfil}\par
\vspace{6pt}
{\centering\fontsize{10.1}{12}\selectfont
\textbf{Globus-IT LLC}\quad \textit{Systems integrator}\quad \href{https://globus-ltd.ru/}{globus-ltd.ru}\par
Unit P24, 5 Kazanskaya Embankment, Nizhny Novgorod 603024, Russia\par}
\vspace{21pt}
}]
\begingroup
\setlength{\parindent}{0pt}
{\centering\large\bfseries Abstract\par}
\vspace{7pt}
\leftskip=1.5em \rightskip=1.5em plus .42em
\small
Over two months, we adapted Qwen3-32B to work with Russian-language corporate documents. In the October training run, the Kullback–Leibler (KL) divergence between the output distributions of the teacher and student fell by 57\% from step~50 to step~17,235. Over the same period, the mean score on LegalBench-RU and F\textsubscript{1} on MultiQ both declined. In November, we rebuilt the corpus and began selecting models based on performance on an internal validation set. We compared Globus with three other models on a final test of 823 tasks. Across 682 public and 128 internal tasks, Globus outperformed \mbox{T-Pro} 2.0 on all 15 applied metrics. On LIBRA Mini, Globus achieved 92 exact matches out of 100, compared with 75 for \mbox{T-Pro}. On DocBench, full-rule F\textsubscript{1} was 69.04\% for Globus and 43.83\% for \mbox{T-Pro}. On LegalBench-RU, their mean scores were 59.01\% and 55.70\%, respectively. On the 13 Ru Arena Hard prompts shared across comparisons, the judge chose \mbox{T-Pro} 10 times and Globus 3 times.\par
\vspace{5pt}
{\fontsize{9.5}{11.4}\selectfont\textit{Keywords.} corporate documents, rule extraction, long context, post-training, distillation, language model evaluation\par}
\endgroup
\begingroup
\renewcommand{\thefootnote}{}
\footnotetext{\raggedright \textit{Funding.} Globus-IT LLC covered the cost of renting computing resources for two months of experiments.\par}
\endgroup
\bodytype

\begin{table*}[t]
\setlength{\parindent}{0pt}
\tbltitle{Final test results across 823 tasks}
\fontsize{8.85}{10.45}\selectfont
\setlength{\tabcolsep}{3.3pt}
\renewcommand{\arraystretch}{1.095}
\begin{tabularx}{\linewidth}{@{}Y C{19pt} C{49pt} C{61pt} C{78pt} C{45pt}@{}}
\toprule
\textbf{Metric} & \textbf{N} & \textbf{\shortstack{\textbf{Qwen3-32B}\\[-.5pt]{\normalfont\fontsize{8.25}{9}\selectfont (base)}}} & \textbf{\shortstack{\textbf{Qwen3-235B}\\[-.5pt]{\normalfont\fontsize{8.25}{9}\selectfont (teacher)}}} & \textbf{\shortstack{\textbf{{\fontsize{8.25}{9.25}\selectfont Globus Qwen3-32B}}\\[-.5pt]{\normalfont\fontsize{8.25}{9}\selectfont (final)}}} & \textbf{\mbox{T-Pro} 2.0} \\
\midrule
DocBench · policies, full-rule F\textsubscript{1} & 12 & 45.15\% & 46.34\% & \textbf{69.04\%} & 43.83\% \\
LIBRA · exact match & 100 & 71/100 & 73/100 & \textbf{92/100} & 75/100 \\
DocBench · policies, importance accuracy & 12 & 48.19\% & 52.04\% & \textbf{73.75\%} & 48.89\% \\
MultiQ · exact match & 64 & 20.31\% & 28.12\% & \textbf{37.50\%} & 29.69\% \\
MultiQ · token-level F\textsubscript{1} & 64 & 36.75\% & 41.68\% & \textbf{47.71\%} & 41.62\% \\
DocBench · fully correct policies & 12 & 0/12 & 0/12 & \textbf{2/12} & 0/12 \\
DocBench · successful grant cases & 10 & 6/10 & 7/10 & \textbf{9/10} & 7/10 \\
DocBench · successful contract cases & 30 & 13/30 & \textbf{20/30} & 16/30 & 15/30 \\
LegalBench-RU · mean by task & 338 & 54.50\% & \textbf{66.19\%} & 59.01\% & 55.70\% \\
LegalBench-RU · mean by task type & 338 & 56.00\% & \textbf{66.89\%} & 59.42\% & 56.97\% \\
RCB · accuracy & 64 & 43.75\% & 45.31\% & \textbf{48.44\%} & 39.06\% \\
RCB · macro-F\textsubscript{1} & 64 & 37.10\% & \textbf{43.11\%} & 40.55\% & 35.14\% \\
Internal tasks · confirmed successes & 128 & 104/128 & 110/128 & \textbf{112/128} & 108/128 \\
DocBench · policies, condition F\textsubscript{1} & 12 & \textbf{95.01\%} & 88.79\% & 92.93\% & 91.60\% \\
ruIFEval · strict accuracy & 64 & 82.81\% & \textbf{90.62\%} & 89.06\% & 71.88\% \\
\midrule
Ru Arena Hard · order-invariant score & 13 & 2:11 & \textbf{8:5} & 3:10 & Opponent \\
\bottomrule
\end{tabularx}
\tblnote{N denotes the number of tasks or, for policies, the number of documents. Several metrics use the same tasks. Each Ru Arena Hard entry lists wins by the model in that column followed by wins by \mbox{T-Pro}. Boldface marks the best result per row. For Arena, this is the most wins against \mbox{T-Pro} on the same 13 prompts.}
\end{table*}

\section{Introduction}\label{sec:1}

When we first discussed building a national language model, we had one month for the initial experiment. How much could we teach the open-weight Qwen3-32B model~\hyperlink{cite.1}{[1]} in that time using contracts, internal regulations, and corporate policies in Russian?

In one of our tasks, we give the model two documents. We ask for the value of a field in the first document, but the value appears only in the second. The model can copy every digit correctly and still get the answer wrong. The correct answer is “The first document does not contain this information.”

Extracting requirements from internal regulations is more challenging. To list the requirements, the model must determine whom each condition applies to, whether it is mandatory, and when an exception applies. If the model confuses an eligibility condition with a registration requirement, the resulting list will contain an incorrect rule.

We tested how well our model, Globus Qwen3-32B, handled these tasks. We compared it with the original Qwen3-32B, the teacher model Qwen3-235B, and the open-weight \mbox{T-Pro} 2.0~\hyperlink{cite.2}{[2]}.

Tsymboi et al.~\hyperlink{cite.3}{[3]} described an approach to post-training on workplace tasks. We chose tasks for which we could verify the answer against a specific passage in a document or by calculation.

\subsection{Why we needed a second month}\label{sec:1.1}

In October 2026, we began with distillation~\hyperlink{cite.4}{[4]}. We trained Qwen3-32B to reproduce the next-token probability distribution of Qwen3-235B. During training, we tracked a single metric, the KL divergence between the teacher and student distributions.

Judging by KL divergence, training was on track. The divergence fell by 57\% from step~50 to step~17,235. At the end of October, we compared the two checkpoints on held-out tasks. The checkpoint we had saved at step~50 performed better on both the legal questions in LegalBench-RU and the tasks in MultiQ. We decided to spend another month investigating how to improve performance on individual tasks.

In November, we returned to the checkpoint from step~50. We corrected reference answers, adjusted the proportions of different task types, and fine-tuned all model weights. We tested LoRA adapters~\hyperlink{cite.5}{[5]} in separate experiments. We selected the configuration based on performance on an internal validation set of 200 tasks and analyzed errors by task type.

\section{Model comparison results}\label{sec:2}

On 100 fact retrieval tasks involving long documents, Globus made 8 errors and \mbox{T-Pro} made 25. When extracting rules from corporate policies, Globus outperformed \mbox{T-Pro} by 25.21 percentage points in full-rule F\textsubscript{1}. Across 338 LegalBench-RU tasks, the mean score for Globus was 3.31 percentage points higher. On ruIFEval, Globus followed all verifiable instructions on 57 of 64 tasks and \mbox{T-Pro} on 46 of 64. The difference was 11 tasks, or 17.19 percentage points (Section~4.3).

\textbf{Globus outperformed \mbox{T-Pro} 2.0 on all 15 applied metrics and ranked first among the four models on nine of them.}

Globus also outperformed its teacher, Qwen3-235B, in fact retrieval and full-rule extraction. On the LIBRA Mini subset, Globus achieved 92 exact matches out of 100, compared with 73 for the teacher and 71 for the original Qwen3-32B. On the DocBench policies, full-rule F\textsubscript{1} scores were 69.04\%, 46.34\%, and 45.15\%, respectively.

Qwen3-235B retained its lead over Globus in mean score on LegalBench-RU (66.19\% vs. 59.01\%) and in the number of successful DocBench contract cases (20 of 30 vs. 16 of 30).

For the final comparison, we generated fresh responses from all four models using identical prompts. We used direct-answer mode at temperature 0 and a limit of 4,096 tokens per response. For \mbox{T-Pro}, we used the publicly available \href{https://huggingface.co/t-tech/T-pro-it-2.0/tree/main}{T-Pro-it-2.0} weights~\hyperlink{cite.2}{[2]}.

For Globus, we loaded a single checkpoint, 20261130-BF16~\hyperlink{cite.6}{[6]}, into vLLM. The results in Table~1 for Globus include the checks that the application performs against the source document.

\begin{table*}[t]
\setlength{\parindent}{0pt}
\tbltitle{Training and validation sets at different stages}
\fontsize{9.05}{10.6}\selectfont
\setlength{\tabcolsep}{4.4pt}
\renewcommand{\arraystretch}{1.10}
\begin{tabularx}{\linewidth}{@{}L{.31\linewidth} R{40pt} R{39pt} Y@{}}
\toprule
\textbf{Data snapshot} & \textbf{Train} & \textbf{Val} & \textbf{Purpose} \\
\midrule
Training mix v6 & 135,303 & 15,346 & Audit of task type imbalance \\
\addlinespace[2.2pt]
Expanded pool & 130,169 & 15,816 & Core and targeted skills \\
\addlinespace[2.2pt]
Pilot subset of the expanded pool & 18,347 & 15,816 & 15,000 core and 3,347 targeted training examples \\
\addlinespace[2.2pt]
Revised batch V1837e & 22,424 & 614 & After quarantine and token count checks \\
\addlinespace[2.2pt]
Full-epoch mix V1972 & 28,152 & 966 & Distinguishing sources and abstaining when information is insufficient \\
\bottomrule
\end{tabularx}
\tblnote{Train denotes records used to update model weights, and Val denotes records used for validation. Each row describes a different version of the data. A given example may appear in several training mixes.}
\end{table*}

On the internal test, Globus received 112 positive ratings out of 128 (87.50\%) and \mbox{T-Pro} received 108 out of 128 (84.38\%). Section~4.3 describes the scoring procedure.

\subsection{Configuration selection}\label{sec:2.1}

In November, we compared configurations on an internal validation set of 200 tasks. In addition to measuring overall performance, we analyzed responses by task type and checked where the model obtained the numbers it used. One LoRA configuration received 180 positive ratings out of 200 but scored lower than the previous configuration on LegalBench-RU and DocBench. When we reviewed the responses, we also found that the model had attributed some numbers to the wrong sources. We kept the previous configuration.

Section~4.1 describes the composition of the datasets. Sections 5.2 and 5.3 report the results of the November experiments.

\section{Preparing the data for document-based tasks}\label{sec:3}

\subsection{From short answers to complete rule sets}\label{sec:3.1}

After the October distillation run, we examined the task formats in the training data. Short question–answer pairs made up most of the corpus. Few tasks involved complex analysis such as comparing conditions across two sources, calculating deadlines, checking amounts, and drafting documents subject to multiple constraints.

In November, we varied the proportions of different task types. For the v6 training mix, we added 176 tasks in which the model had to combine two facts and 1,952 tasks involving individual rules. We also included examples of extracting complete rule sets with rule importance labels and adjusted how often we deliberately repeated short question–answer pairs. Table~2 shows the composition of the training mixes at several stages of the study.

\subsection{Checking model and reference answers}\label{sec:3.2}

In late October, we checked whether the source documents supported the answers to 173,963 document-based tasks out of 187,099 original records. The remaining 13,136 records did not involve documents. The teacher rechecked disputed cases and controls. We accepted 169,894 tasks after the audit and quarantined 4,069 records because of disagreements over the assessment, truncated sources, or suspected errors.

A spot check revealed errors that had passed the automatic screening. In the first batch of policy extraction tasks, the filter accepted 11 of 24 borderline examples. In the legal training mix, we found an incorrect day of the week and a specific payment deadline given even though the month of disbursement was unknown.

The original grounding check penalized the model even when the source genuinely lacked the requested information. We revised the scoring rule to accept “insufficient information” in such cases. Once we identified these borderline cases, we audited all records using stricter rules and manually reviewed disputed judgments.

\subsection{Rebuilding the corpus}\label{sec:3.3}

We added legal scenarios, multiple-choice and binary inference tasks, tasks requiring comparison across documents, three-way textual entailment tasks, and business memos. For the legal subset, we used statutory and regulatory texts and official guidance tied to specific versions of the law. We compiled separate tasks on applying legal provisions, performing calculations, and citing sources. For calculation tasks, we generated reference answers with an algorithm whose output can be verified against the inputs.

In one series of tasks, we gave the model two documents and asked about a particular field in the first. Only the second document contained that information. We counted an answer as correct if it stated that the information was missing from the first document.

The expanded pool contained 145,985 records, including 139,149 from the vetted corporate corpus and 6,836 from targeted batches. We assigned 130,169 records to the training set and 15,816 to the validation set (Table~3). The 860 training rows from the official RCB training split came from 430 original pairs, each presented in two answer formats. The 2,910 training rows for three-way inference on corporate documents came from 970 original groups.

When measuring the size of each training mix, we counted each answer format as a separate row. The row count therefore differs from the number of original tasks.

\begin{table}[htb]
\setlength{\parindent}{0pt}
\tbltitle{Composition of the expanded pool}
\fontsize{9.2}{10.8}\selectfont
\setlength{\tabcolsep}{3.0pt}
\renewcommand{\arraystretch}{1.13}
\begin{tabularx}{\linewidth}{@{}Y R{34pt} R{31pt}@{}}
\toprule
\textbf{Source or task type} & \textbf{Train} & \textbf{Val} \\
\midrule
Previously vetted corporate corpus & 123,860 & 15,289 \\
RCB, official training split & 860 & 200 \\
MultiQ, official training split & 1,369 & 129 \\
Legal scenarios & 440 & 61 \\
Multiple-choice legal questions & 440 & 61 \\
Binary legal inference & 78 & 12 \\
Logical inference on corporate documents & 2,910 & 39 \\
Business correspondence based on corporate documents & 212 & 25 \\
\midrule
\textbf{Total} & \textbf{130,169} & \textbf{15,816} \\
\bottomrule
\end{tabularx}
\end{table}

\begin{table*}[t]
\setlength{\parindent}{0pt}
\tbltitle{Final test composition and evaluation metrics}
\fontsize{9.5}{11.35}\selectfont
\setlength{\tabcolsep}{4.4pt}
\renewcommand{\arraystretch}{1.25}
\begin{tabularx}{\linewidth}{@{}L{.248\linewidth} C{44pt} Y@{}}
\toprule
\textbf{Dataset} & \textbf{Size} & \textbf{Evaluation criteria} \\
\midrule
ruIFEval~\hyperlink{cite.7}{[7]} & 64 & Proportion of prompts for which the model followed all verifiable instructions \\
\addlinespace[3.5pt]
RCB~\hyperlink{cite.8}{[8, 9]} & 64 & Accuracy and macro-F\textsubscript{1} for textual inference across three classes (entailment, contradiction, and unknown) \\
\addlinespace[3.5pt]
LegalBench-RU~\hyperlink{cite.10}{[10]} & 338 & Legal tasks, calculations, and information extraction. We selected 338 of 846 tasks and computed averages by item and by task type. \\
\addlinespace[3.5pt]
MultiQ~\hyperlink{cite.9}{[9]} & 64 & Token-level F\textsubscript{1} and exact match on questions requiring multiple facts \\
\addlinespace[3.5pt]
LIBRA~\hyperlink{cite.11}{[11]} & 100 & Three of the six LIBRA Mini task families, with context lengths of 4k and 8k \\
\addlinespace[3.5pt]
DocBench, Russian subset~\hyperlink{cite.12}{[12]} & 52 & A compact, verifiable set of 10 grants, 30 contracts, and 12 policies. We measured document-level success and rule extraction precision and recall. \\
\addlinespace[3.5pt]
Internal documents & 128 & Confirmed success under the scoring rubric. We tracked judge errors and cases with insufficient information separately. \\
\addlinespace[3.5pt]
Ru Arena Hard~\hyperlink{cite.13}{[13]} & 13 of 24 & Open-ended generation. We compared all three models with \mbox{T-Pro} on the same 13 prompts. \\
\bottomrule
\end{tabularx}
\end{table*}

For 3,276 records from the targeted batches, we confirmed that the prompt, answer, and template together fit within the 8,192-token limit. Table~3 counts all 6,836 targeted records, including the remaining 3,560. The full pool contains 139,149 + 6,836 = 145,985 records.

In each training mix, we separated records used to update the weights (Train) from those used to monitor training (Val). In October, we tracked KL divergence on the validation set. We excluded all final test tasks from both splits.

Before training, we checked hashes, verified the split by source family, and compared the exact wording of prompts. An early audit led us to remove 475 training records that overlapped with evaluation tasks. We also checked document provenance because a paraphrase may differ in wording from the original text.

For the pilot run, we prepared a training mix of 15,000 core and 3,347 targeted rows. Table~2 reports the size of the pilot separately from that of the expanded pool.

\section{Evaluation}\label{sec:4}

\subsection{Task selection and comparison protocol}\label{sec:4.1}

We designed the evaluation to measure the skills needed to work with corporate documents. We used public datasets to assess how well models read contracts and policies, apply the law to human resources, procurement, and tax matters, locate facts in long texts, and compare information across sources. RCB and ruIFEval added tests of logical inference and instruction following. We excluded code generation, algorithmic tasks, and standalone math problems. We included applied calculations based on documents and legal provisions.

In late October, we evaluated the model on 810 held-out tasks. We drew 682 from public benchmarks and developed 128 in-house. In November, we selected the configuration using a separate internal validation set of 200 tasks. We also used a separate set of 552 public tasks in our experiments. For the final comparison, we generated fresh answers to the same 810 tasks and added 13 Ru Arena Hard prompts common to all comparisons. The final test comprised 823 tasks (Table~4).

We excluded test tasks from training. When we evaluated Globus, the application checked generated answers against the documents.

The earlier set of 552 tasks included 192 from ruIFEval, 131 from RCB, 40 from MultiQ, 50 from LegalBench-RU, and 139 from three LIBRA task families.

When checking for overlap, we also compared source texts. For example, we excluded four pairs from the RCB training examples because they used the same text as examples in the public evaluation set.

On Ru Arena Hard, we evaluated the quality of open-ended responses, including reviews, user stories, and proposals for collaboration.

\subsection{Selecting a common set of Ru Arena Hard prompts}\label{sec:4.2}

\begin{table*}[t]
\setlength{\parindent}{0pt}
\tbltitle{95\% confidence intervals for key metrics}
\fontsize{9}{10.5}\selectfont
\setlength{\tabcolsep}{4.4pt}
\renewcommand{\arraystretch}{1.095}
\begin{tabularx}{\linewidth}{@{}Y C{48pt} C{64pt} C{48pt} C{64pt}@{}}
\toprule
\textbf{Metric} & \textbf{Globus} & \textbf{95\% CI} & \textbf{\mbox{T-Pro}} & \textbf{95\% CI} \\
\midrule
ruIFEval · strict accuracy & 57/64 & 79.1–94.6\% & 46/64 & 59.9–81.4\% \\
RCB · accuracy & 31/64 & 36.6–60.4\% & 25/64 & 28.1–51.3\% \\
MultiQ · exact match & 24/64 & 26.7–49.7\% & 19/64 & 19.9–41.8\% \\
LIBRA · exact match & 92/100 & 85.0–95.9\% & 75/100 & 65.7–82.5\% \\
DocBench · grant success & 9/10 & 59.6–98.2\% & 7/10 & 39.7–89.2\% \\
DocBench · contract success & 16/30 & 36.1–69.8\% & 15/30 & 33.2–66.8\% \\
DocBench · fully correct policies & 2/12 & 4.7–44.8\% & 0/12 & 0.0–24.2\% \\
Internal · confirmed success & 112/128 & 80.7–92.2\% & 108/128 & 77.1–89.7\% \\
\bottomrule
\end{tabularx}
\end{table*}

Position bias in automatic judges is well documented~\hyperlink{cite.14}{[14]}. On Ru Arena Hard, we hid model names and showed \href{https://huggingface.co/mistralai/Mistral-Large-3-675B-Instruct-2512/tree/main}{Mistral Large~3~(2512)}~\hyperlink{cite.15}{[15]} each pair of answers twice, reversing the order (A/B and B/A). We awarded a win only if the judge chose the same model’s answer both times.

On each of the 24 original prompts, we compared the base Qwen3-32B model, the Qwen3-235B teacher, and Globus individually against \mbox{T-Pro}. We included a prompt in the final test only if the judge consistently selected a winner in each of the three comparisons. If any comparison produced a tie, a judging error, or a result that depended on presentation order, we excluded the prompt for all models. We did the same for incomplete answers.

We excluded 11 of the 24 prompts. In nine cases, the choice depended on presentation order. One case was a tie, and one answer was incomplete. The remaining 13 prompts formed a common set for all three comparisons. We counted each prompt once in the final test.

On these prompts, the win–loss records against \mbox{T-Pro} were 3:10 for Globus, 2:11 for the base Qwen3-32B model, and 8:5 for Qwen3-235B.

We used Qwen3-235B for distillation and technical checks of answer structure. Mistral Large~3 determined the winner. Experts spot-checked disputed pairs and a random sample of pairs.

\subsection{Interpreting the metrics}\label{sec:4.3}

KL denotes the Kullback–Leibler divergence between the teacher’s and student’s output distributions. We computed it on held-out tokens during the first epoch. In later experiments, cross-entropy (CE) measured the average negative log probability the model assigned to the reference tokens.

Exact match requires the entire normalized answer to match the reference. Token-level F\textsubscript{1} allows partial matches. RCB macro-F\textsubscript{1} averages scores across classes. In DocBench, a condition matches if the field, operator, and value all match. A full rule match also requires agreement on rule importance.

On the internal test, an automatic judge assessed each answer individually against predefined criteria. We calculated the success rate over all 128 tasks, counting only correctly parsed positive judgments as successes.

We calculated 95\% Wilson intervals~\hyperlink{cite.16}{[16]} for the success rates of Globus and \mbox{T-Pro} (Table~5).

On the 100 LIBRA Mini tasks, Globus achieved 92 exact matches and \mbox{T-Pro} achieved 75. Let \(k\) be the number of tasks that only \mbox{T-Pro} solved. Then \(k + 17\) tasks were solved only by Globus. Since Globus made eight errors, \(k\) ranges from 0 to 8. Assuming independent tasks, the two-sided exact McNemar test gives \mbox{\(p \leq 0.0046\)} in all nine cases, without adjustment for multiple comparisons.

On ruIFEval, Globus made seven errors and satisfied all instructions on 11 more tasks than \mbox{T-Pro}. Here, \(k\) ranges from 0 to 7. Assuming independent tasks, the same test shows a statistically significant advantage for Globus in all eight cases (\(p \mathrel{\leq} 0.0433\) at \(\alpha = 0.05\), without adjustment for multiple comparisons).

\section{What the experiments showed}\label{sec:5}

\subsection{Why we returned to step 50 after the October run}\label{sec:5.1}

\begin{table}[htb]
\setlength{\parindent}{0pt}
\tbltitle{Comparison of two checkpoints from the October run}
\fontsize{9.25}{10.7}\selectfont
\setlength{\tabcolsep}{3.0pt}
\renewcommand{\arraystretch}{1.13}
\begin{tabularx}{\linewidth}{@{}Y C{36pt} C{48pt}@{}}
\toprule
\textbf{Metric} & \textbf{Step~50} & \textbf{Step~17,235} \\
\midrule
Validation KL (120 tasks, 5,468 tokens) & 0.13404 & 0.05792 \\
ruIFEval, strict accuracy & 82.81\% & 81.25\% \\
RCB, accuracy & 45.31\% & 46.88\% \\
LegalBench-RU, mean score & 54.50\% & 49.90\% \\
MultiQ, F\textsubscript{1} & 36.82\% & 34.32\% \\
Internal validation, confirmed successes & 173/200 & 184/200 \\
\bottomrule
\end{tabularx}
\end{table}

In October, we updated all weights in BF16 by minimizing the forward KL divergence over the full vocabulary. We used a linear warmup over 200 steps to reach a learning rate of \mbox{\(5\times 10^{-6}\)}, followed by cosine decay. By step~17,235, the model had seen 114,654 examples and the learning rate had fallen to \mbox{\(3.88\times 10^{-6}\)}.

On the 120 validation tasks, KL divergence fell from 0.13404 at step~50 to 0.05792 at step~17,235. At the end of October, we assessed the change in answer quality on the held-out test set. The mean score on LegalBench-RU fell from 54.50\% to 49.90\%, and F\textsubscript{1} on MultiQ fell from 36.82\% to 34.32\%. RCB accuracy rose from 45.31\% to 46.88\%. The last row of Table~6 shows a separate comparison of the same checkpoints on our 200-task internal validation set. The number of correct answers on that set rose from 173 to 184.

\begin{table*}[t]
\setlength{\parindent}{0pt}
\tbltitle{Timeline of key experiments and decisions}
\fontsize{9.05}{10.8}\selectfont
\setlength{\tabcolsep}{4.4pt}
\renewcommand{\arraystretch}{1.10}
\begin{tabularx}{\linewidth}{@{}L{.168\linewidth} L{.345\linewidth} Y@{}}
\toprule
\textbf{Period} & \textbf{What we tested} & \textbf{What we decided} \\
\midrule
\textit{October} & Decline in KL during training and answer quality after the run & Return to step~50 and select the configuration using the internal validation set \\
\addlinespace[2.2pt]
\textit{Early November} & Scoring and weight updates on MultiQ & Use V142 as the baseline checkpoint \\
\addlinespace[2.2pt]
\textit{Mid-November} & Paired tests, new sources, and generation limits & Establish fixed validation sets \\
\addlinespace[2.2pt]
\textit{November 20–24} & Rehearsal of previously learned skills, dialogue scenarios, and MultiQ & Use V900 as a stable baseline for further experiments \\
\addlinespace[2.2pt]
\textit{November 24–26} & Cross-entropy, short answers, and long inputs & Adjust the training procedure after detecting a drop in performance on legal tasks \\
\addlinespace[2.2pt]
\textit{November 25–27} & RCB class balancing, LoRA scaling, KL anchoring, and data quarantine & Add a check for insufficient information \\
\addlinespace[2.2pt]
\textit{November 27–28} & Full November epoch (28,152 records) & Confirm that lower CE does not guarantee better performance on Arena \\
\addlinespace[2.2pt]
\textit{November 28–29} & Legal tasks, deadlines, calculations, and contracts & Add calculation examples and verify reference answers \\
\addlinespace[2.2pt]
\textit{November 29–30} & Final round of data selection and adapter calibration & Adopt the tested settings for the final configuration \\
\bottomrule
\end{tabularx}
\end{table*}

We chose the step~50 checkpoint for further work. At that point, the model performed better at answering legal questions, connecting facts, and following instructions. All three skills are essential for analyzing an internal regulation and compiling a list of its requirements.

\subsection{November experiments with training data and answer scoring}\label{sec:5.2}

One of our first November experiments showed how easily an error can go unnoticed when reviewing an internal regulation. After 100 steps on training mix v6, the model still extracted conditions well, with a condition F\textsubscript{1} of 95.01\%. However, full-rule F\textsubscript{1}, which also accounts for rule importance, fell from 45.15\% to 42.88\%.

At step~250, we examined how the model prioritized rules. Of the 58 rules it extracted, it labeled 56 as critical. The reference list contained 25 critical rules. With so many rules marked as critical, it was difficult to tell which requirements to check first. We stopped training at step~376.

In another series of experiments, we explored how to improve answers to questions that required combining several facts. After a few weight updates, we evaluated the model on the early set of 552 tasks. Our model scored 81.25\% on ruIFEval compared with 62.50\% for \mbox{T-Pro}. On MultiQ, the corresponding scores were 46.10\% and 30.21\% (F\textsubscript{1}).

In a separate experiment (V153), 100 updates raised F\textsubscript{1} on MultiQ from 36.82\% to 46.80\%. At the same time, the mean score on LegalBench-RU fell to 54.0\% and accuracy on LIBRA fell to 71\%. The model fell into repetition loops when answering two legal questions. We rejected this configuration.

For each error we analyzed, we checked the original example, the reference answer, and the scoring program. For tasks involving sequences of events, we varied the structure of the source text and checked how the program extracted the final answer. In separate experiments, we varied how often we repeated tasks the model had already mastered, the adapter scaling factor, and the reasoning budget (Table~7).

On the RuCoS diagnostic subset, both models answered 83 of 128 questions correctly. When we manually reviewed 20 synthetic answers, we found that the scoring program had rejected a correct place name because of its grammatical case. Another experiment required the models to track several parallel sequences of events. The October model solved one of the 20 tasks and \mbox{T-Pro} solved seven. We used these examples only for diagnosis.

We tested two changes using saved responses from a single checkpoint before the adapters were merged. Revising the way we handled event sequences increased the number of exact matches on LIBRA Mini from 85 to 93 out of 100. After we refined the checks for numerical thresholds, full-rule F\textsubscript{1} on DocBench rose from 54.46\% to 71.12\%.

\subsection{Full fine-tuning and LoRA experiments}\label{sec:5.3}

In some November runs, we updated all the weights of Qwen3-32B. In others, we trained LoRA adapters. We also varied the composition of the corpus and examined how training on new examples affected skills the model had already acquired.

On the November subset of LegalBench-RU, the mean score fell from 54\% to 48\% as we continued training on the original mix. With new tasks added to the mix, the score was 44\%. In an experiment with long source texts, the LIBRA score rose from 42.45\% to 43.88\%, while F\textsubscript{1} on MultiQ fell from 47.17\% to 44.30\%.

In a pilot experiment, we combined new tasks with repetitions of tasks the model had already mastered. After we balanced the labels, performance on RCB improved, while the score on legal tasks fell first to 46\% and then to 40\%. In one adapter experiment, we reduced the LoRA scaling factor. The model then correctly answered four of the five legal questions we tested.

For the full November epoch, we chose a training mix of 28,152 records. In selecting the configuration, we prioritized performance on legal tasks and accepted a small decline on LIBRA. For the final configuration, we merged the calibrated adapters and the base weights into a single BF16 checkpoint.

\section{How performance changed on document tasks}\label{sec:6}

\subsection{Legal tasks and calculations}\label{sec:6.1}

During validation, we found that the models often made mistakes when calculating interest and late payment penalties or formatting numbers. Thousands separators in \LaTeX{} were one source of formatting errors. Adding more statutory provisions did not resolve arithmetic errors or errors in identifying the relevant time periods.

When preparing the reference answers, we checked the calculations against structured source data and verified citations to legal provisions.

Across 338 LegalBench-RU tasks, the mean score was 59.01\% for Globus and 55.70\% for \mbox{T-Pro}, a difference of 3.31 percentage points.

When we averaged scores across task types, Globus led \mbox{T-Pro} by 2.45 percentage points (59.42\% vs. 56.97\%). The teacher still ranked first on both metrics in Table~1.

On one pilot set of tasks requiring short extracts, the automatic filter accepted all 48 answers, but the scoring program marked only 4 as correct. We excluded this set from training because the reference answers were too long and followed the wording of the questions too closely.

\subsection{Rule extraction and fact retrieval from long texts}\label{sec:6.2}

Reviewing an internal regulation requires extracting each rule in full. On DocBench, the model receives credit for a condition if it correctly identifies the field, comparison operator, and value. To receive credit for the full rule, it must also assign the correct level of importance.

For corporate policies, we created examples that required the model to distinguish among conditions governing eligibility, registration, and ownership. For contracts, we included clauses granting permission and clauses specifying exceptions. For long-context tasks, we added examples that required the model to reconstruct the sequence of states of an object. We included these examples in the expanded pool and used them to train the adapters.

In policy rule extraction, the largest gain over the original Qwen3-32B came from assessing rule importance. Across 12 DocBench policies, accuracy rose from 48.19\% to 73.75\% (+25.56 percentage points). Condition F\textsubscript{1} fell from 95.01\% to 92.93\% (\(-\)2.08 percentage points). Overall, full-rule F\textsubscript{1} rose from 45.15\% to 69.04\% (+23.89 percentage points).

The difference between the two models matters when compiling a list of requirements. Globus and \mbox{T-Pro} had similar condition F\textsubscript{1} scores (92.93\% and 91.60\%, respectively). When we also required the models to specify the importance of each rule, the F\textsubscript{1} gap widened to 25.21 percentage points (69.04\% vs. 43.83\%).

At the document level, Globus extracted every rule without error in 2 of the 12 policies. Each of the other three models scored 0 out of 12. For the remaining ten documents, the lists of rules that Globus produced still required verification against the source.

To evaluate long-context performance, we selected three of the six LIBRA Mini task families and used context lengths of 4k and 8k. On this subset, Globus matched the reference answer in 92 of 100 cases and \mbox{T-Pro} in 75.

Globus had 68\% fewer mismatches than \mbox{T-Pro} (8 vs. 25). The absolute difference in exact match rates was 17 percentage points.

\subsection{Retention of related skills}\label{sec:6.3}

Globus outperformed the original Qwen3-32B on 14 of the 15 applied metrics. The only decline was in condition F\textsubscript{1} on DocBench. On ruIFEval, the number of prompts for which the model followed all instructions rose from 53 to 57 out of 64. On RCB, the number of correct answers rose from 28 to 31 out of 64, and macro-F\textsubscript{1} rose from 37.10\% to 40.55\%.

\subsection{Reproducibility}\label{sec:6.4}

We recorded the versions of the model weights, prompt manifests, and evaluation scripts. References~[\hyperlink{cite.1}{1}, \hyperlink{cite.2}{2}, \hyperlink{cite.6}{6}–\hyperlink{cite.13}{13}, \hyperlink{cite.15}{15}] provide links to the models and public datasets.

We compared Globus with \href{https://huggingface.co/t-tech/T-pro-it-2.0/tree/main}{T-Pro-it-2.0}~\hyperlink{cite.2}{[2]}. On Ru Arena Hard, \href{https://huggingface.co/mistralai/Mistral-Large-3-675B-Instruct-2512/tree/main}{Mistral Large~3~(2512)}~\hyperlink{cite.15}{[15]} judged response pairs under the protocol in Section~4.2. We recorded the versions of both models at the time of the experiment.

We used the following revision of Globus-Qwen3-32B-20261130-BF16~\hyperlink{cite.6}{[6]}.\par\noindent{\fontsize{9.7}{11.8}\selectfont\texttt{81e8b682799d1f548d9dca7d371ebacf627d2c95}\par}

\section{Conclusion}\label{sec:7}

\textbf{Over two months, we adapted Qwen3-32B to work with Russian-language corporate documents. In the final comparison, Globus outperformed \mbox{T-Pro} 2.0 on all 15 applied metrics and ranked first among the four models on nine of them.}

On LIBRA Mini, Globus made 68\% fewer errors than \mbox{T-Pro} (8 vs. 25). On DocBench, full-rule F\textsubscript{1} was 25.21 percentage points higher for Globus than for \mbox{T-Pro}. On LegalBench-RU, Globus led by 3.31 percentage points in mean score. On open-ended generation tasks in Ru Arena Hard, the automatic judge preferred \mbox{T-Pro} in 10 of 13 comparisons with Globus.

We recommend starting with two tasks, retrieving facts from long documents and compiling lists of requirements from internal regulations. When looking up a fact, a specialist can immediately check the answer against the source. When reviewing an internal regulation, the specialist needs to identify which requirements are mandatory. This is where the difference between the models is particularly clear. Their condition F\textsubscript{1} scores are similar, but when the evaluation also accounts for rule importance, Globus scores 69.04\% compared with 43.83\% for \mbox{T-Pro}.

\section*{References}
\addcontentsline{toc}{section}{References}
\begingroup\small\raggedright\setlength{\parskip}{3.7pt}\interlinepenalty=10000
\refentry{1}{Yang A., Li A., Yang B. et al. Qwen3 Technical Report. 2025.}{\href{https://arxiv.org/abs/2505.09388}{arXiv:2505.09388}.}
\refentry{2}{T-Tech. T-Pro-it-2.0.}{\href{https://huggingface.co/t-tech/T-pro-it-2.0}{Model card}\,\textperiodcentered\,\href{https://huggingface.co/t-tech/T-pro-it-2.0/tree/main}{Weights}}
\newpage
\refentry{3}{Tsymboi et al. From Production Traffic to Post-Training: Building a Self-Hosted LLM That Covers the Corporate Request Mix.}{\href{https://arxiv.org/abs/2609.01572}{arXiv:2609.01572}.}
\refentry{4}{Hinton G., Vinyals O., Dean J. Distilling the Knowledge in a Neural Network. 2015.}{\href{https://arxiv.org/abs/1503.02531}{arXiv:1503.02531}.}
\refentry{5}{Hu E. J., Shen Y., Wallis P. et al. LoRA: Low-Rank Adaptation of Large Language Models. 2021.}{\href{https://arxiv.org/abs/2106.09685}{arXiv:2106.09685}.}
\refentry{6}{Globus-AI. Globus-Qwen3-32B-\allowbreak{}20261130-BF16. 2026.}{\href{https://huggingface.co/Globus-AI/Globus-Qwen3-32B-20261130-BF16}{Hugging~Face}.}
\refentry{7}{NLP Core Team. ruIFEval instructions and evaluation code.}{\href{https://github.com/NLP-Core-Team/ruIFEval}{GitHub}.}
\refentry{8}{Shavrina et al. RussianSuperGLUE.}{\href{https://arxiv.org/abs/2010.15925}{arXiv:2010.15925}.}
\refentry{9}{Fenogenova A., Chervyakov A., Martynov N. et al. MERA: A Comprehensive LLM Evaluation in Russian. Proceedings of ACL, 2024.}{\href{https://aclanthology.org/2024.acl-long.534/}{doi:10.18653/v1/2024.acl-long.534}.}
\refentry{10}{LegalBench-RU. Data and scoring scripts.}{\href{https://github.com/AlsKozlov/legalbench-ru}{GitHub}.}
\refentry{11}{AI Forever. Dataset card for the updated LIBRA dataset.}{\href{https://huggingface.co/datasets/ai-forever/LIBRA}{Hugging~Face}.}
\refentry{12}{DocBench. A Russian-language dataset of document processing tasks.}{\href{https://github.com/megamen32/docbench}{GitHub}.}
\refentry{13}{T-Tech. Ru Arena Hard dataset card.}{\href{https://huggingface.co/datasets/t-tech/ru-arena-hard}{Hugging~Face}.}
\refentry{14}{Zheng L., Chiang W.-L., Sheng Y. et al. Judging LLM-as-a-Judge with MT-Bench and Chatbot Arena. 2023.}{\href{https://arxiv.org/abs/2306.05685}{arXiv:2306.05685}.}
\refentry{15}{Mistral AI. Mistral Large 3, 675B Instruct (2512).}{\href{https://huggingface.co/mistralai/Mistral-Large-3-675B-Instruct-2512}{Model card}\,\textperiodcentered\,\href{https://huggingface.co/mistralai/Mistral-Large-3-675B-Instruct-2512/tree/main}{Weights}}
\refentry{16}{NIST/SEMATECH. e-Handbook of Statistical Methods. Confidence intervals for proportions.}{\href{https://www.itl.nist.gov/div898/handbook/prc/section2/prc241.htm}{NIST}.}
\endgroup
\end{document}